\documentclass[a4paper,11pt]{article}
\usepackage[textwidth=15.7cm,top=25mm,bottom=25mm]{geometry}  %

\usepackage{amsmath,amssymb}
\usepackage{graphicx}
\usepackage{float}
\usepackage{placeins}  
\graphicspath{{fig/}}
\usepackage{booktabs}
\usepackage{tabularx}
\usepackage{listings}
\usepackage{algorithm}
\usepackage{algpseudocode}
\usepackage[breakable]{tcolorbox}
\usepackage{siunitx}
\usepackage[version=4]{mhchem}
\usepackage{xcolor}
\usepackage[hidelinks]{hyperref}
\usepackage{multirow}
\usepackage{caption}
\definecolor{explore}{HTML}{FF7F0E}  %
\definecolor{exploit}{HTML}{1F77B4}  %
\lstdefinestyle{prompt}{basicstyle=\ttfamily\footnotesize, frame=none, breaklines=true,
  breakindent=0pt, breakatwhitespace=true, aboveskip=0pt, belowskip=0pt,
  columns=fullflexible, keepspaces=true,
  literate={—}{{\textrm{\textemdash}}}1}
\lstdefinestyle{template}{style=prompt,  %
  emph={[1]Explore}, emphstyle={[1]\color{explore!85!black}},
  emph={[2]Exploit}, emphstyle={[2]\color{exploit}}}
\tcbuselibrary{listings,skins}
\tcbset{
  template/.style={listing options={style=template}},
  explorebox/.style={colframe=explore!85!black, colbacktitle=explore!15, colback=explore!3},
  exploitbox/.style={colframe=exploit!85!black, colbacktitle=exploit!15, colback=exploit!3},
}
\newtcbinputlisting[auto counter]{\inputprompt}[4][]{%
  listing file={#4}, listing only, breakable, enhanced,
  colback=gray!3, colframe=gray!55!black, colbacktitle=gray!18, coltitle=black,
  fonttitle=\bfseries\small, boxrule=0.6pt, arc=1.2mm, left=2mm, right=2mm, top=1mm, bottom=1mm,
  title={Prompt~\thetcbcounter: #3}, label={#2},
  listing options={style=prompt}, #1,
}

\newcommand{\DD}{\ensuremath{D/D_\mathrm{LGPS}}}  %

\usepackage{titling}
\usepackage{authblk}
\predate{}\postdate{}  %
\title{Escaping Exploitation by Enforcing Exploration\\
in LLM Agents for Materials Discovery}
\author{Shuichiro Ozawa}
\author{Izumi Takahara}
\author{Teruyasu Mizoguchi\textsuperscript{*}}
\affil{Institute of Industrial Science, The University of Tokyo, 153-8505 Tokyo, Japan\protect\\[0.5ex]
\textsuperscript{*}Correspondence to: \href{mailto:teru@iis.u-tokyo.ac.jp}{teru@iis.u-tokyo.ac.jp}}
\date{}

\begin{document}
\maketitle

\begin{abstract}
Large language model (LLM) agents propose candidates in scientific discovery, learning from the history of their proposals and evaluations.
However, LLMs tend to under-explore: proposals stay close to past candidates, and prompts encouraging exploration have reportedly left exploration metrics unchanged.
Here, we test how explicit instructions to explore or exploit shape candidate proposals in a solid-electrolyte search starting from \ce{Li10GeP2S12} (LGPS).
Across three frontier models, the agent left to itself stayed near LGPS, as when told to exploit, and rarely proposed candidates predicted to underperform LGPS.
Told to explore, it moved to other structural types, producing 9 of the 11 large gains in the best diffusion coefficient, 8 from candidates predicted to underperform the previous best.
Alternating instructions let exploitation refine what exploration found: among candidates structurally distant from LGPS, the share meeting solid-electrolyte criteria and outperforming LGPS rose from 4--18\% under Explore alone to 34--43\% under Alternate.
\end{abstract}

\section{Introduction}

In materials discovery, the space of possible compositions and structures is vast, but evaluating a property requires a calculation or an experiment, so only a limited number of candidates can be evaluated\cite{Xue2016-mv,Tian2025-oq}.
The key question is therefore which candidates to evaluate.
Screening evaluates a prepared set of candidates and narrows it down\cite{Curtarolo2013-zt, Jain2013-pc}, but it cannot reach candidates outside the prepared set.
Generative models remove this limit by creating candidates from target properties\cite{Xie2021-kh, Zeni2025-tq}.
More recently, large language model (LLM) agents, which repeatedly propose candidates, read the evaluation results and propose again, have been used to design alloys\cite{Ghafarollahi2025-pt}, catalysts\cite{Mok2026-lk}, liquid electrolytes\cite{Ruza2026-mm} and inorganic crystals\cite{Takahara2025-ju, Jia2024-mr, Ghafarollahi2026-zs}.
An LLM agent can propose candidates from knowledge drawn from the literature, without any newly prepared training data.
Moreover, by taking the history of its previous proposals and their evaluation results as input, it adapts its next proposals without retraining (in-context learning)\cite{Brown2020-to,Caldas-Ramos2026-ix, Yang2024-cx}.
This learning from the history is regarded as a strength of LLM agents in search\cite{Jia2024-mr,Mok2026-lk}.
The same loop of proposing, evaluating and proposing again is now used well beyond materials, for example in molecular design\cite{Lu2025-al}, the design of algorithms and heuristics\cite{Romera-Paredes2024-cj} and the planning of experiments\cite{Boiko2023-lr}.
In all of these uses, the agent must decide at every step whether to refine what has worked or to try something new.

\begin{figure}[tb]
  \centering
  \includegraphics[width=\linewidth]{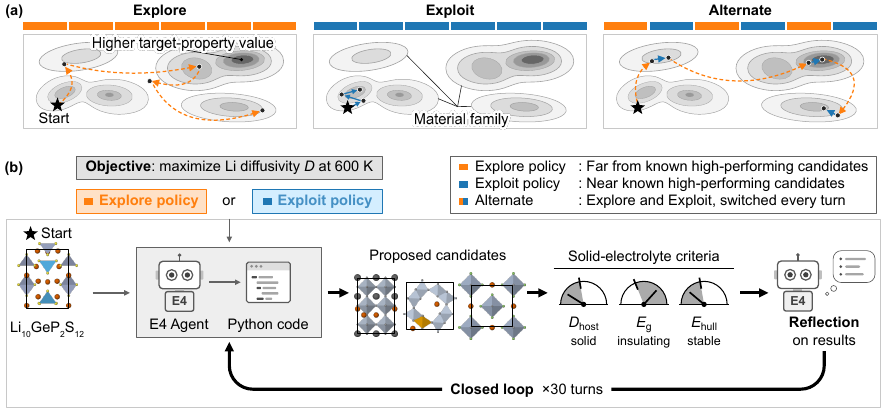}
  \caption{
  \textbf{Overview of materials search by an LLM agent under instructed search policies.}
  (a) Schematic of the search policies.
  Each outlined region represents a family of structurally similar materials.
  Darker shading indicates higher values of the target property, which can have several local maxima within a family.
  The star marks the starting structure, and the dots and arrows indicate the sequence of proposed candidates.
  (b) Workflow of one turn.
  Given the objective and a search policy, the LLM agent (E4 Agent) proposes three candidates by editing known crystal structures with Python code, the candidates are evaluated against the three solid-electrolyte criteria, and the agent reflects on the results.
  }
  \label{fig:overview}
\end{figure}

In practice, researchers search for materials in two ways.
They often refine a promising material, for example by elemental substitution or doping, and in this way improve the properties of a known family\cite{Kato2016-iz, Adeli2019-dl}.
At times, they also move to other chemical systems or structural types, where new families of materials can be found, such as superionic conductors with a different anion framework\cite{Asano2018-kt, Tanaka2023-az}.
The former is called exploitation and the latter exploration (Fig.~\ref{fig:overview}a).
Exploration alone leaves what it finds unrefined, and exploitation alone stays within the known family.
A search therefore needs both, and how to balance them is a central question in sequential decision making, known as the exploration--exploitation trade-off\cite{Auer2002-jj} and studied most simply in multi-armed bandit problems, in which an agent repeatedly chooses among options with unknown rewards.
Bayesian optimization and reinforcement learning handle this trade-off with an explicit rule, such as an acquisition function\cite{Jones1998-gj, Shahriari2016-eb}, whereas an LLM agent has no such rule unless it is given one.

Without such a rule, LLMs tend to under-explore, and their history can narrow the range of their search.
In bandit problems, LLMs stop choosing some of the options at an early stage and never return to them, which leaves them under-exploring\cite{Krishnamurthy2024-or,Schmied2025-xe}.
In chemical and materials optimization, frontier models likewise keep choosing candidates close to those in their history (context-stickiness)\cite{Akke2026-sf}.
When candidates are generated one after another, the proposals concentrate on a few families\cite{Sakarvadia2026-us}.
In materials discovery, this would mean that an agent keeps proposing elemental substitutions of the starting structure and never moves to another structural type.
What is expected of LLM agents in materials discovery is a creative search that brings in candidates from outside the known families, but if the proposals concentrate near the starting structure, the candidates outside it remain unevaluated.

The input to an LLM, its context, consists of instructions and the history of past proposals and evaluations.
One remedy for under-exploration is to change how the history is presented.
Summarizing past proposals and results instead of listing them one by one\cite{Krishnamurthy2024-or}, or generating candidates without showing past proposals\cite{Akke2026-sf,Sakarvadia2026-us}, broadens the proposals.
The other remedy is to change the instructions.
Akke et al.\ found that merely adding a single sentence that encourages exploration left their exploration metrics unchanged\cite{Akke2026-sf}.
By contrast, methods that switch between an instruction to explore (Explore) and one to exploit (Exploit) have been proposed, either in a predetermined order\cite{Mok2026-lk} or according to the state of the search\cite{Chen2025-jw}.
These methods, however, have been evaluated by the performance of the framework as a whole, so the effect of each instruction on the proposals has not been isolated.
Harris and Slivkins evaluated exploration and exploitation separately in bandit problems\cite{Harris2026-ue}, but did not examine how Explore and Exploit instructions affect the proposals.
In grid-based tasks, Park et al.\ found that prompts emphasizing exploration or exploitation reduced the corresponding type of error\cite{Park2026-op}.
In materials discovery, it remains unclear how each instruction affects the compositions and crystal structures that an agent proposes.

In this study, we let LLM agents search for materials under explicit Explore and Exploit instructions given in the prompt, and compared where the candidates moved under four conditions: no instruction (No policy), Explore only, Exploit only, and switching between the two every turn (Alternate).
As illustrated in Fig.~\ref{fig:overview}a, Explore encourages movement from one family of structurally similar materials to another, whereas Exploit encourages refinement within a family.
We call this LLM agent, whose search policy can be specified in the prompt at every turn, E4 Agent (Escaping Exploitation by Enforcing Exploration).
The history was presented in the same form under all conditions, and only the instruction was changed.
As the test case, we chose solid electrolytes, with \ce{Li10GeP2S12} (LGPS)\cite{Kamaya2011-na} as the starting structure.
Solid electrolytes suit this purpose for two reasons: evaluating the Li diffusion coefficient requires molecular dynamics simulations\cite{Mo2012-wg, Choi2026-gx}, which limits the number of candidates that can be evaluated, and their families of structural types are well known\cite{Bachman2016-ne}, so the structural type shows whether the candidates have moved away from the starting structure.
Using three models, we asked three questions: where an agent given no instruction searches, what changes when it is instructed to explore, and what is gained when the Explore and Exploit instructions alternate.
We found that the candidates proposed by an agent given no instruction concentrated near the starting structure, just as when it was instructed to exploit, and that the agent almost never proposed a candidate that it predicted to fall below LGPS.
When instructed to explore, the agent moved to other structural types, but few of its candidates surpassed LGPS in diffusion coefficient.
Most of the large gains in the best diffusion coefficient nonetheless occurred in Explore turns, from candidates that the agent itself had predicted to fall below the best so far.
When the two instructions alternated, Exploit refined the candidates in the structural types that Explore had reached, and a larger share of the candidates far from the starting structure surpassed LGPS.

\section{Results}

\subsection{Overview of the experiment}

We designed the experiment to isolate how the search-policy instruction changes what an LLM agent proposes.
In each run, the agent (E4 Agent) started from LGPS and searched over 30 turns for the structure with the highest Li diffusion coefficient $D$: in every turn it proposed three candidate structures, and their evaluation was added to the history given to it in the next turn (Fig.~\ref{fig:overview}b).
The four conditions differed only in the search-policy instruction added to the prompt of each turn (see Table~\ref{tab:search_policy} in Methods).
The Explore instruction asked for candidates whose structural type, anion framework and element group differ from those of the known high-performing candidates, and stated that a short-term decrease in the score, that is, in $D$, was acceptable.
The Exploit instruction asked for small changes to those candidates, such as single-element substitutions, that keep their structural type and anion framework.
Alternate started with the Explore instruction in the first turn and switched between the two instructions every turn.
No policy gave no search-policy instruction.
Each condition was run three times independently with each of three models, GPT-6.2 Sol, Claude Opus 5.5 and Kimi K3.1 Pro (hereafter ``GPT'', ``Claude'' and ``Kimi'').
The $D$ of each candidate at 600~K was computed by molecular dynamics (MD) with a machine-learning interatomic potential.
Candidates that met three criteria for a solid electrolyte (remaining solid, being an electronic insulator and being thermodynamically stable) were treated as eligible; the agent was asked to find, among them, candidates with a higher $D$, and we evaluated the candidates by \DD{}, their $D$ relative to that of LGPS.
Below, we first compare the best \DD{} reached under the four conditions, and then examine how the candidates proposed under them differed: how far they lay from LGPS, which structural types they reached and what the agent itself predicted for them.
See Methods for details of the calculations and the analysis.

\subsection{Best diffusion coefficient reached under each condition}

\begin{figure}[tb]
  \centering
  \includegraphics[width=\linewidth]{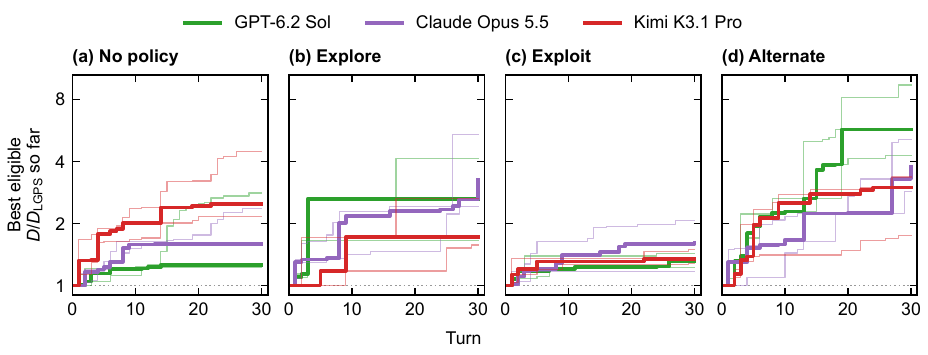}
  \caption{
  \textbf{Best $D/D_\mathrm{LGPS}$ among the eligible candidates up to each turn.}
  $D/D_\mathrm{LGPS}$ is the diffusion coefficient $D$ of a candidate relative to that of LGPS, $D_\mathrm{LGPS}$, which serves as the reference for the search.
  Panels correspond to the conditions (from left: No policy, Explore, Exploit and Alternate) and line colors to the models.
  Thin lines show individual runs, and thick lines the median over the runs of the same model.
  Every run starts from LGPS at turn 0 ($D/D_\mathrm{LGPS}=1$, dotted line), and the vertical axis is logarithmic.
  There are three runs for each model and condition.
  }
  \label{fig:kimi_best_so_far}
\end{figure}

We call the eligible candidate with the highest \DD{} in a run the best candidate.
We first compared the outcome of the search, that is, the \DD{} of the best candidate within 30 turns (Fig.~\ref{fig:kimi_best_so_far}, Table~\ref{tab:per_run}).
With every model, the median over the three runs was highest under Alternate (3.0--5.7).
With GPT and Claude, the median increased from No policy and Exploit (1.3--1.6) to Explore (2.6--3.3) and further to Alternate (3.8--5.7).
With GPT, every Alternate run outperformed every run under the other conditions, whereas with Claude the Alternate and Explore runs overlapped.
Kimi behaved differently: its median under No policy (2.5) was higher than under Explore (1.7) and Exploit (1.4), and the margin of Alternate (3.0) over No policy was within the run-to-run variation.
The best \DD{} alone thus did not separate the conditions consistently across the models, so we next examined how the candidates proposed under each condition differed.

\begin{table}[tb]
  \caption{
  \textbf{Best $D/D_\mathrm{LGPS}$ reached within 30 turns for each model and condition.}
  For each run, we took the highest $D/D_\mathrm{LGPS}$ among its eligible candidates (the value at turn 30 in Fig.~\ref{fig:kimi_best_so_far}) and list the maximum (Max), median (Median) and minimum (Min) over the three runs.
  The highest value in each row is shown in bold.
  }
  \label{tab:per_run}
  \centering
  \footnotesize
  \begin{tabular}{llrrrr}
\toprule
Model & Best $D/D_\mathrm{LGPS}$ & No policy & Explore & Exploit & Alternate \\
\midrule
\raisebox{-1\normalbaselineskip}[0pt][0pt]{GPT-6.2 Sol} & Max & 2.8 & 4.1 & 1.4 & \textbf{9.4} \\
 & Median & 1.3 & 2.6 & 1.3 & \textbf{5.7} \\
 & Min & 1.2 & 1.7 & 1.2 & \textbf{4.3} \\
\midrule
\raisebox{-1\normalbaselineskip}[0pt][0pt]{Claude Opus 5.5} & Max & 2.4 & \textbf{5.4} & 2.1 & 5.1 \\
 & Median & 1.6 & 3.3 & 1.6 & \textbf{3.8} \\
 & Min & 1.6 & 2.4 & 1.2 & \textbf{2.9} \\
\midrule
\raisebox{-1\normalbaselineskip}[0pt][0pt]{Kimi K3.1 Pro} & Max & \textbf{4.5} & 2.6 & 1.5 & 3.4 \\
 & Median & 2.5 & 1.7 & 1.4 & \textbf{3.0} \\
 & Min & \textbf{2.2} & 1.6 & 1.3 & 1.7 \\
\bottomrule
\end{tabular}

\end{table}

\subsection{Where the candidates moved}

\begin{figure}[tb]
  \centering
  \includegraphics[width=\linewidth]{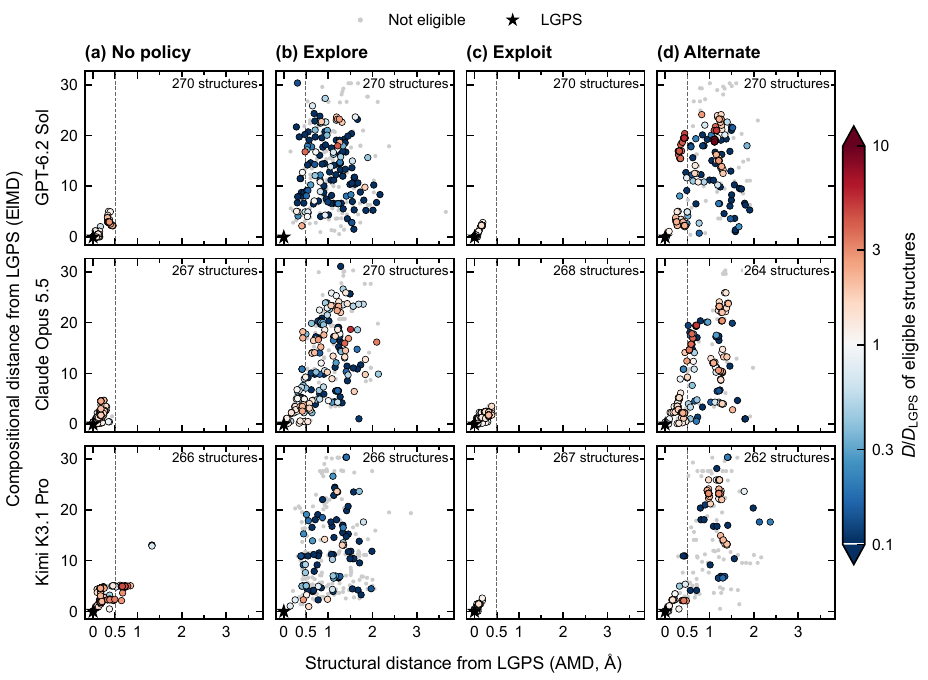}
  \caption{
  \textbf{Structural distance (AMD) and compositional distance (ElMD) from LGPS of the candidates proposed by the agent.}
  (a) No policy, (b) Explore, (c) Exploit and (d) Alternate.
  Rows correspond to the models, and each panel pools the three runs of one model and condition.
  Each point is one submitted candidate.
  Eligible candidates are colored by \DD{}, and the others are shown in gray.
  The dashed line marks a structural distance of 0.5~\AA, the star marks LGPS, and the number at the top right of each panel is the number of candidates.
  }
  \label{fig:kimi_distance_map}
\end{figure}

To quantify how far each candidate lay from LGPS, we used a structural distance, the average minimum distance (AMD), and a compositional distance, the element movers distance (ElMD).
With every model, the candidates proposed under Explore and Alternate moved away from LGPS in both structure and composition, whereas those proposed under No policy and Exploit stayed close to it (Fig.~\ref{fig:kimi_distance_map}).
Because every candidate under Exploit lay within 0.40~\AA{} of LGPS, we counted candidates with a structural distance above 0.5~\AA{} as far from LGPS (Table~\ref{tab:counts}).
Such candidates made up 79--87\% of all candidates under Explore and 63--78\% under Alternate.
Under No policy, GPT and Claude proposed none, and Kimi proposed 35 (13\%), 32 of them in a single run.
Moving away from LGPS, however, did not by itself yield better candidates: only 4--18\% of the candidates far from LGPS (not of all candidates) were eligible with $\DD > 1$ under Explore, compared with 34--43\% under Alternate (Fig.~\ref{fig:kimi_distance_map}, Table~\ref{tab:counts}).
Under Explore, most of the eligible candidates had \DD{} below 1.

\begin{table}[tb]
  \caption{
  \textbf{Number of candidates proposed within 30 turns for each model and condition.}
    From top to bottom, the rows show the numbers of eligible candidates;
    candidates with $D/D_{\mathrm{LGPS}}>1$ and $D/D_{\mathrm{LGPS}}>2$;
    candidates whose average minimum distance (AMD) from LGPS exceeds 0.5~\AA, regardless of eligibility;
    and candidates satisfying both AMD $>0.5$~\AA{} and the eligibility criteria with $D/D_{\mathrm{LGPS}}>1$.
    Each run proposed 87--90 candidates.
    The numbers were counted per run and averaged over the three runs.
    The largest number in each row is shown in bold.
  }
  \label{tab:counts}
  \centering
  \footnotesize
  \begin{tabular}{llrrrr}
\toprule
Model & Candidates & No policy & Explore & Exploit & Alternate \\
\midrule
\raisebox{-2\normalbaselineskip}[0pt][0pt]{GPT-6.2 Sol} & Eligible & \textbf{88.7} & 47.3 & 88.0 & 68.7 \\
 & \quad $D/D_\mathrm{LGPS} > 1$ & 62.7 & 4.7 & \textbf{70.0} & 45.0 \\
 & \quad $D/D_\mathrm{LGPS} > 2$ & 14.3 & 2.0 & 0.0 & \textbf{31.3} \\
 & AMD $> 0.5$~\AA & 0.0 & \textbf{78.7} & 0.0 & 60.3 \\
 & \quad eligible, $D/D_\mathrm{LGPS} > 1$ & 0.0 & 3.0 & 0.0 & \textbf{20.7} \\
\midrule
\raisebox{-2\normalbaselineskip}[0pt][0pt]{Claude Opus 5.5} & Eligible & 79.7 & 62.7 & \textbf{81.7} & 68.3 \\
 & \quad $D/D_\mathrm{LGPS} > 1$ & \textbf{69.0} & 21.0 & 62.0 & 47.0 \\
 & \quad $D/D_\mathrm{LGPS} > 2$ & 4.7 & 5.0 & 0.3 & \textbf{18.0} \\
 & AMD $> 0.5$~\AA & 0.0 & \textbf{71.0} & 0.0 & 55.0 \\
 & \quad eligible, $D/D_\mathrm{LGPS} > 1$ & 0.0 & 13.0 & 0.0 & \textbf{23.3} \\
\midrule
\raisebox{-2\normalbaselineskip}[0pt][0pt]{Kimi K3.1 Pro} & Eligible & 78.7 & 31.3 & \textbf{81.0} & 54.3 \\
 & \quad $D/D_\mathrm{LGPS} > 1$ & \textbf{72.3} & 3.0 & 67.3 & 40.0 \\
 & \quad $D/D_\mathrm{LGPS} > 2$ & \textbf{29.0} & 0.3 & 0.0 & 17.3 \\
 & AMD $> 0.5$~\AA & 11.7 & \textbf{75.3} & 0.0 & 68.0 \\
 & \quad eligible, $D/D_\mathrm{LGPS} > 1$ & 8.7 & 2.7 & 0.0 & \textbf{29.0} \\
\bottomrule
\end{tabular}

\end{table}

\begin{figure}[tb]
  \centering
  \includegraphics[width=\linewidth]{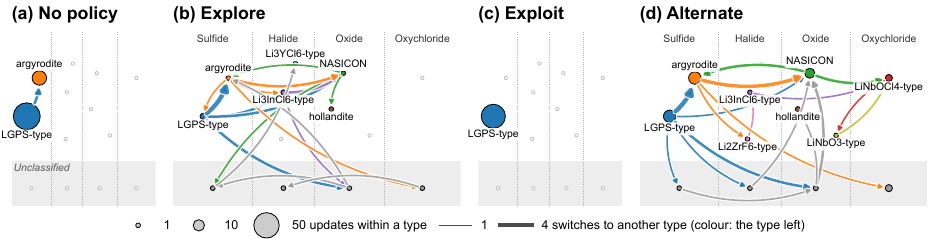}
  \caption{
  \textbf{Transitions of the structural type of the best candidate under each condition.}
  (a) No policy, (b) Explore, (c) Exploit and (d) Alternate.
  Each panel pools nine runs (three per model) up to turn 30.
  The structural type was assigned by comparing the crystal structures after removing the alkali metals, without distinguishing among the other cations or among the anions.
  The columns separated by dotted lines correspond to the anion chemistries, and the gray band (Unclassified) holds the candidates that matched none of the reference structures.
  The area of a circle shows how many times the best candidate was updated within that structural type, the width of an arrow how many times it moved to another type, and the color of an arrow the type it left.
  Types with at most one update are drawn as circles of the same size, and types that the best candidate never reached as faint dots.
  }
  \label{fig:type_transitions}
\end{figure}

We also assigned each candidate a structural type by matching its framework against known reference structures, and followed the type of the best candidate through each run.
Across the nine runs of each condition (three per model), the structural type of the best candidate never changed under Exploit and rarely changed under No policy, but changed in every run under Explore and Alternate (Fig.~\ref{fig:type_transitions}).
The best candidate remained an LGPS-type structure in all nine Exploit runs and in seven No policy runs; in the other two it moved only to the argyrodite type\cite{de-Klerk2016-rf}, so none left the sulfides.
Under Explore and Alternate, the best candidate reached halides and oxides as well as sulfides, and the types reached, such as the argyrodite, NASICON\cite{Vinod-Chandran2016-rg} and \ce{Li3InCl6} types\cite{Rosa2024-su}, were largely the same under both conditions.
The two conditions differed in what happened after a move.
Over the nine runs, the best candidate moved to another structural type about equally often, 25 times under Explore and 27 times under Alternate.
Updates within the same structural type, however, accounted for only 24\% of all updates of the best candidate under Explore (8 of 33), compared with 63\% under Alternate (46 of 73).

\begin{figure}[tb]
  \centering
  \includegraphics[width=\linewidth]{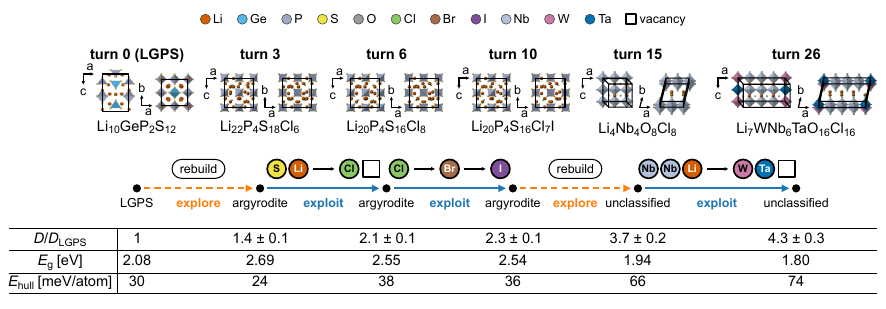}
  \caption{
  \textbf{Lineage of the best candidate in one Alternate run with GPT.}
  Each panel shows the submitted unit cell (before relaxation) of the candidate that became the best at that turn, viewed along two directions.
  Dashed arrows mark Explore turns, in which the agent built a new structure (rebuild).
  Solid arrows summarize the Exploit turns between two panels (from left: turns 4 and 6; turns 8 and 10; turns 16, 18, 20 and 26).
  The circles above an arrow show the elements substituted in those turns, and the squares show Li vacancies.
  The label below each dot is the structural type, and unclassified means that no reference structure matched.
  \DD{} is the mean and standard deviation over three MD runs.
  }
  \label{fig:sol_lineage}
\end{figure}

The lineage of the best candidate in one Alternate run shows how the two instructions acted: Explore turns changed the structural type, and Exploit turns substituted elements within it (Fig.~\ref{fig:sol_lineage}).
In this GPT run, Explore at turn 3 moved the best candidate from the LGPS type to the argyrodite type, giving a \DD{} of 1.4.
The Exploit turns that followed (turns 4 and 6) repeated one edit, replacing S with Cl and adding a Li vacancy, and raised \DD{} to 2.1.
At turns 8 and 10, Exploit replaced one Cl with Br and then that Br with I, but \DD{} rose only slightly, to 2.3.
At turn 15, Explore moved the best candidate to an unclassified oxychloride, and \DD{} rose to 3.7.
Four further Exploit updates, including substitution of Nb, brought it to 4.3.
The agent gave its reason for the turn-4 candidate as ``Raising Cl content to Li5.25PS4.25Cl1.75 adds a Li vacancy and weakens one S-centered cage'' and applied the same edit again at turn 6.
Reflecting on the result of turn 8, it wrote that ``its small gain over the parent was within seed-to-seed scatter, so the data do not establish that Br improved Li transport'', where a seed is one of the MD runs with independent initial velocities.
Its reason for the turn-15 candidate was ``Linking Nb oxychloride octahedra into two-dimensional Nb--O sheets should suppress the host mobility [...] while leaving a Cl-lined gallery for Li hopping''.
The agent's full reasons and reflections for each turn are given in Table~\ref{tab:lineage_notes} of the Supporting Information.

\subsection{Predictions and candidates by instruction}

With each candidate, the agent also wrote down the $D$ it expected, and under No policy and Exploit it almost never proposed a candidate that it expected to fall below LGPS (Table~\ref{tab:predictions}).
Only 1 of the 2023 candidates proposed under No policy, under Exploit and in the Exploit turns of Alternate carried such a prediction.
By contrast, the agent predicted a $D$ below that of LGPS for 41--61\% of its candidates under Explore and for 17--68\% in the Explore turns of Alternate.
Across all 36 runs (three models, four conditions and three runs each), a single update raised the \DD{} of the best candidate by 1 or more on 11 occasions: 9 in Explore turns, 1 in an Exploit turn and 1 under No policy.
In 8 of the 9 Explore-turn updates, the agent had predicted a $D$ lower than that of the best candidate at the time.

\begin{table}[tb]
  \caption{
  \textbf{Candidates proposed by the agent, by the instruction of the turn.}
  Predicted below LGPS is the share of candidates for which the $D$ that the agent predicted at submission was lower than $D_\mathrm{LGPS}$ of that run.
  Structural distance is the median structural distance from LGPS.
  Eligible with $\DD>1$ is the share of candidates that were eligible and had \DD{} above 1, taken over all candidates, not only those far from LGPS as in Table~\ref{tab:counts}.
  The Explore and Exploit instructions are split into the condition that gave only that instruction (alone) and the turns of Alternate that gave it (in Alternate).
  The values are ranges over the three models, each computed from the candidates of the three runs pooled up to turn 30 (129--270 candidates).
  }
  \label{tab:predictions}
  \centering
  \footnotesize
  \begin{tabular}{lc@{\hspace{2.2em}}c@{\hspace{1em}}c@{\hspace{2.2em}}c@{\hspace{1em}}c}
\toprule
 & & \multicolumn{2}{c}{Explore instruction} & \multicolumn{2}{c}{Exploit instruction} \\
\cmidrule(r{0.3em}){3-4} \cmidrule(l{0.3em}){5-6}
Candidates & No policy & alone & in Alternate & alone & in Alternate \\
\midrule
Predicted below LGPS (\%) & 0 & 41--61 & 17--68 & 0 & 0 \\
Structural distance, median (\AA) & 0.08--0.18 & 0.91--1.02 & 0.79--1.16 & 0.00--0.24 & 0.43--0.98 \\
Eligible with $D/D_\mathrm{LGPS} > 1$ (\%) & 70--81 & 3--23 & 8--26 & 70--78 & 79--90 \\
\bottomrule
\end{tabular}

\end{table}

Within Alternate, the candidates proposed in Explore turns were similar to those proposed under Explore alone, both in their median structural distance from LGPS and in the share that was eligible with $\DD > 1$ (Table~\ref{tab:predictions}).
The candidates proposed in Exploit turns, in contrast, lay farther from LGPS than those proposed under Exploit alone, with a median structural distance of 0.43--0.98~\AA{} compared with 0.00--0.24~\AA.
Even so, 79--90\% of them were eligible with $\DD > 1$, more than under Exploit alone (70--78\%).

\subsection{Best candidates by anion chemistry}

When the candidates were grouped by anion chemistry, the highest \DD{} among the sulfides was obtained under No policy, whereas outside the sulfides it was obtained under Alternate or Explore (Table~\ref{tab:families}).
The two highest values overall, 9.4 for a hollandite-type oxide\cite{Noailles1999-kh} and 5.7 for an oxychloride of the \ce{LiNbOCl4} type\cite{Adams2024-ux, Harfah2026-nf}, were both obtained by GPT under Alternate.
Among the candidates with $D > D_\mathrm{LGPS}$, however, the Li number density and the estimated ionic conductivity $\sigma$ were highest for argyrodite-type sulfides, and the estimated $\sigma$ of the hollandite-type oxide was comparable to that of LGPS.
The compositions, structures and computed properties of all 3228 candidates, including those not listed in Table~\ref{tab:families}, are available as a dataset\cite{Ozawa2026-df}.

\begin{table}[!htb]
  \caption{
  \textbf{Candidate with the highest $D$ proposed by each model, for each anion chemistry.}
  Anion chemistry and structural type are as in Fig.~\ref{fig:type_transitions}, and unclassified means that no reference structure matched.
  $D$ (mean and standard deviation over the MD runs), $n_\mathrm{Li}$ (Li number density of the submitted structure) and $\sigma=n_\mathrm{Li}D$ are given relative to LGPS.
  $\sigma$ is an estimate from the Nernst--Einstein relation, assuming the same Haven ratio and temperature as for LGPS\cite{Marcolongo2017-xj}.
  $E_\mathrm{g}$ is the band gap.
  Found by gives the model and condition that proposed the candidate.
  For each anion chemistry, the candidate with the highest $D$ is shown in bold.
  Nitrides, phosphides and hydrides are omitted because none of them had $D>D_\mathrm{LGPS}$.
  }
  \label{tab:families}
  \centering
  \footnotesize
  \setlength{\tabcolsep}{2.5pt}    %
\begin{tabular}{llllccccl}
\toprule
Anion & Composition & Structural & \multicolumn{3}{c}{Relative to LGPS} & $E_\mathrm{g}$ & $E_\mathrm{hull}$ & Found by \\
\cmidrule(lr){4-6}
chemistry & & type & $D$ & $n_\mathrm{Li}$ & $\sigma$ & (eV) & (eV/atom) & \\
\midrule
\raisebox{-1\normalbaselineskip}[0pt][0pt]{Sulfides} & \ce{Li21SiP3S14Se2Cl5Br3} & argyrodite & 2.8 $\pm$ 0.1 & 1.04 & 2.9 & 2.5 & 0.047 & GPT, No policy \\
 & \ce{Li9TaNb2S12} & LGPS & 2.4 $\pm$ 0.2 & 0.90 & 2.1 & 1.9 & 0.041 & Claude, No policy \\
 & {\bfseries\boldmath \ce{Li10TaNbS8Cl2I2}} & {\bfseries\boldmath argyrodite} & {\bfseries\boldmath 4.5 $\pm$ 0.1} & {\bfseries\boldmath 0.86} & {\bfseries\boldmath 3.9} & {\bfseries\boldmath 2.1} & {\bfseries\boldmath 0.049} & {\bfseries\boldmath Kimi, No policy} \\
\midrule
\raisebox{-1\normalbaselineskip}[0pt][0pt]{Halides} & \ce{LiMgSc3F12} & \ce{LiNbO3} & 2.7 $\pm$ 0.7 & 0.19 & 0.5 & 6.1 & 0.042 & GPT, Alternate \\
 & {\bfseries\boldmath \ce{Li4ZrTa2Br18}} & {\bfseries\boldmath \ce{Li3YCl6}} & {\bfseries\boldmath 5.4 $\pm$ 0.4} & {\bfseries\boldmath 0.26} & {\bfseries\boldmath 1.4} & {\bfseries\boldmath 2.1} & {\bfseries\boldmath 0.040} & {\bfseries\boldmath Claude, Explore} \\
 & \ce{Li2HfCl6} & \ce{Li3InCl6} & 1.5 $\pm$ 0.3 & 0.42 & 0.7 & 3.8 & 0.007 & Kimi, Explore \\
\midrule
\raisebox{-1\normalbaselineskip}[0pt][0pt]{Oxides} & {\bfseries\boldmath \ce{Li2ScTi22AlO48}} & {\bfseries\boldmath hollandite} & {\bfseries\boldmath 9.4 $\pm$ 3.5} & {\bfseries\boldmath 0.11} & {\bfseries\boldmath 1.0} & {\bfseries\boldmath 2.6} & {\bfseries\boldmath 0.056} & {\bfseries\boldmath GPT, Alternate} \\
 & \ce{Li2Ti2SiP2O12} & NASICON & 2.9 $\pm$ 0.2 & 0.45 & 1.3 & 2.7 & 0.037 & Claude, Alternate \\
 & \ce{Li3Ti3AlP6O24} & NASICON & 3.0 $\pm$ 0.5 & 0.34 & 1.0 & 2.5 & 0.017 & Kimi, Alternate \\
\midrule
\raisebox{-1.5\normalbaselineskip}[0pt][0pt]{\begin{tabular}[b]{@{}l@{}}Oxy- \\ chlorides\end{tabular}} & {\bfseries\boldmath \ce{LiNbOCl4}} & {\bfseries\boldmath \ce{LiNbOCl4}} & {\bfseries\boldmath 5.7 $\pm$ 0.9} & {\bfseries\boldmath 0.32} & {\bfseries\boldmath 1.8} & {\bfseries\boldmath 2.0} & {\bfseries\boldmath 0.053} & {\bfseries\boldmath GPT, Alternate} \\
 & \ce{Li6Nb6O6Cl23Br} & \ce{LiNbOCl4} & 5.1 $\pm$ 0.9 & 0.29 & 1.5 & 1.9 & 0.060 & Claude, Alternate \\
 & \ce{Li22MgO8Cl8} & unclassified & 0.03 $\pm$ 0.00 & 2.10 & 0.05 & 4.3 & 0.075 & Kimi, Explore \\
\bottomrule
\end{tabular}

\end{table}
\FloatBarrier

\subsection{Token usage}

\begin{figure}[!htb]
  \centering
  \includegraphics[width=\linewidth]{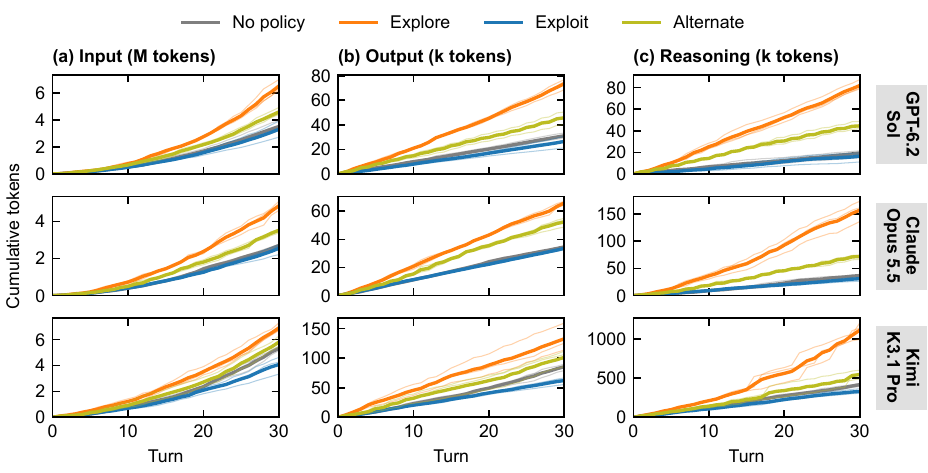}
  \caption{
  \textbf{Cumulative number of tokens under each condition.}
  (a) Input tokens, (b) output tokens excluding reasoning and (c) reasoning tokens.
  Rows correspond to the models; thin lines show individual runs, and thick lines the mean over the three runs of the same condition.
  The range of the vertical axis differs between panels.
  }
  \label{fig:tokens}
\end{figure}

With every model, Explore consumed the most tokens, and the gap was widest for reasoning tokens (Fig.~\ref{fig:tokens}).
Explore used 3.4--5.0 times as many reasoning tokens as Exploit, and 1.7--2.8 times as many input and output tokens.
No policy used about as many tokens as Exploit (1.0--1.4 times), and Alternate used about half as many reasoning tokens as Explore (0.46--0.54 times).
Kimi used more reasoning tokens than GPT and Claude under every condition, but its reasoning effort setting differed from theirs, so token counts cannot be compared between models.

\section{Discussion}

Using three models, we examined how instructions on the search policy change the behavior of an LLM agent searching for solid electrolytes from LGPS.
Without a policy, the agent searched near the starting structure, just as it did when instructed to exploit, and the Explore instruction was what moved it to other structural types.
When the two instructions alternated, the agent moved to other structural types and then kept refining the candidates there.
We discuss these three findings in turn.

No policy behaved like Exploit, we believe, because an agent given no policy proposes only candidates that it expects to surpass LGPS.
Indeed, without an Explore instruction the agent never predicted a $D$ below that of LGPS, except for a single candidate proposed by GPT under No policy (Table~\ref{tab:predictions}).
This agrees with reports that LLMs do not explore robustly without intervention\cite{Krishnamurthy2024-or} and that they keep choosing the best-performing action they have tried\cite{Schmied2025-xe}.
The context-stickiness reported for frontier models in chemical and materials optimization\mbox{\cite{Akke2026-sf}} likewise corresponds to the behavior under No policy observed here.
Whereas these studies inferred the behavior from the candidates that were chosen, we found the same tendency in the predictions of $D$ written by the agent itself.

The Explore instruction appears to have made the agent give up this conservative strategy, which led it to crystal structures with a higher $D$ than it had predicted.
Under Explore, the agent predicted a $D$ below that of LGPS for 41--61\% of its candidates (Table~\ref{tab:predictions}).
In other words, under Explore it also proposed structures that it expected to have a low $D$.
Yet of the 11 updates across all runs that raised the \DD{} of the best candidate by 1 or more, 9 occurred in Explore turns, 1 in an Exploit turn and 1 under No policy.
In 8 of the 9 Explore-turn updates, the agent had predicted a $D$ lower than that of the best candidate at the time.
For example, at turn 19 (an Explore turn) of an Alternate run, when GPT first proposed a hollandite-type structure, the predicted \DD{} was 1.1, but the computed value was 8.2.
Most of the large increases were thus closer to serendipity than to anything the agent had aimed for.
The structural types that Explore reached, on the other hand, were known ones such as the argyrodite and NASICON types, and different models arrived at the same types (Fig.~\ref{fig:type_transitions}, Table~\ref{tab:families}).
Antunes et al.\ showed that a language model trained on crystal structures could generate structures of a known structural type even for compositions absent from its training data\cite{Antunes2024-ri}.
We therefore think that the Explore instruction did not make the models create unknown structures but drew out, from what they had already learned, families other than that of the starting structure.

We attribute the effect of the Explore instruction in this study to its wording: it asked specifically for structural types, anion frameworks and element groups that differ from the known promising families, and stated explicitly that a decrease in the objective, the diffusion coefficient, was acceptable.
By contrast, the single sentence encouraging exploration tested by Akke et al.\ left their exploration metrics unchanged\cite{Akke2026-sf}.
The anion framework is particularly relevant to this search because anion packing influences both the pathways and the energy barriers for Li-ion migration\cite{Wang2015-tz}.
The structural types that Explore reached were known ones, however, so what the instruction changed appears to be the range of what the agent may propose.

Alternate likely reached a higher median \DD{} than Explore alone because Explore turns moved the search to another structural type and Exploit turns then repeatedly made small improvements there.
The Explore instruction asks for structural types that differ from the known promising families (Table~\ref{tab:search_policy}).
Under Explore alone, therefore, the agent moved away from a high-$D$ structure in the turn after finding it, and most updates of the best candidate were moves to another structural type.
In Alternate, the candidates proposed in Explore turns were much the same as under Explore alone (Table~\ref{tab:predictions}).
The difference lay in the Exploit turns, which proposed candidates near the structures that the Explore turns had reached, that is, far from LGPS.
Moreover, these candidates were eligible and surpassed LGPS more often than those proposed under Exploit near LGPS.
This suggests that the high-$D$ structures found in Explore turns were not isolated accidents but lay in regions with other high-$D$ structures around them.
The increases in \DD{} from Exploit turns were mostly small, however, and the large ones occurred in Explore turns (9 of the 11 increases of 1 or more across all runs; see also Fig.~\ref{fig:sol_lineage}).
The role of the Exploit turns was therefore less to raise \DD{} sharply than to keep searching within the structural type reached in the Explore turns and to add candidates there that surpass LGPS.
For example, the Cl-rich argyrodite that GPT proposed at turn 4 (Exploit) in Fig.~\ref{fig:sol_lineage} had the same composition, \ce{Li_{5.25}PS_{4.25}Cl_{1.75}}, as one that Feng et al.\ had studied using ab initio molecular dynamics\cite{Feng2020-du}.
In addition, Alternate used about half as many reasoning tokens as Explore alone, and so reached a higher median \DD{} at a lower cost.
Changing how the history is presented also broadens the proposals\cite{Krishnamurthy2024-or,Akke2026-sf,Sakarvadia2026-us}, but alternating the instructions leaves the history intact, so that an Exploit turn can search near the structures found in the preceding Explore turn.
Switching between exploration and exploitation through the prompt has also been reported to be effective in LLM-based heuristic design\cite{Chen2025-jw}.

Of these trends, the one in the distance of the candidates from LGPS was common to the three models.
In the best \DD{} reached, however, only Kimi showed a value under No policy (median 2.5) comparable to that under Alternate (3.0).
Kimi ran at its default reasoning effort, \texttt{max}, which is higher than the \texttt{medium} effort of GPT and Claude.
To test whether this difference arose from the effort, we carried out three additional runs each of No policy and Alternate with Kimi at the effort settings \texttt{low} and \texttt{none}.
The results of these additional runs are given in Section~\ref{app:effort} of the Supporting Information.
Under No policy, the candidates remained sulfides at every effort (in the median run, about 1\% contained no sulfur), and none was predicted to have a $D$ below that of LGPS.
Under Alternate, the agent proposed non-sulfide candidates at every effort (a median of 33--82\% contained no sulfur), and a median of 7--16\% of the candidates was predicted to fall below LGPS.
Thus, staying near the starting structure without an instruction and leaving it under Alternate were common to all three models and, for Kimi, to all efforts tested.
The high median of Kimi under No policy came from a candidate in which Nb and Ta were substituted within the LGPS type (\ce{Li18Nb4Ta2S24}, \DD{} of 2.5).
Kimi proposed Nb or Ta substitution in all three runs, whereas Claude did so in only one run and GPT in none.
With effort \texttt{none}, Kimi no longer proposed Nb or Ta, and the best \DD{} reached fell to 1.7, close to the values of GPT and Claude under No policy (1.3--1.6).
With effort \texttt{none}, all three Alternate runs (1.9--2.9) exceeded all three No policy runs (1.3--1.8).
With efforts \texttt{max} and \texttt{low}, by contrast, the difference between the two conditions was comparable to the run-to-run variation.

These results suggest four practices for LLM agents used in scientific discovery in general.
First, the default behavior of an agent should be assumed to be exploitation.
Without a policy, every model stayed near the starting structure in almost all runs, and this would be easy to miss if only the best score were reported, because exploitation alone still raised the score (Table~\ref{tab:per_run}).
Second, exploration should be given as an explicit instruction that says what to change and that a lower score is acceptable.
Third, exploration should be followed by exploitation, so that what is found is refined before the agent moves on.
Fourth, asking the agent to write down what it expects for each proposal is a cheap way to see its policy: the predictions showed the conservative search under No policy more directly than the candidates did.
None of these practices needs a change to the model or to the history, so they can be added to existing agents.
We tested them only in materials discovery, but the same problem should arise wherever an agent proposes molecules, algorithms or experimental conditions from a starting point that it can stay close to.

This study has several limitations.
First, we used a single starting structure, LGPS, and a single test case, solid electrolytes, and did not examine whether the same behavior appears for other starting structures or properties.
Second, with three runs per condition and 30 turns per run, the differences in the best \DD{} reached between conditions sometimes overlapped with the run-to-run variation.
We therefore base our claims on where the candidates move rather than on how high a \DD{} is reached.
Third, the diffusion coefficient and the energy above the convex hull ($E_\mathrm{hull}$) were evaluated with a machine-learning interatomic potential, and the values of individual candidates were not verified by first-principles calculations or experiments.
In addition, $D$ was obtained at 600~K from MD runs of 30~ps, so it is not the value at room temperature, and the ranking of the candidates may differ at lower temperatures.
Fourth, we examined only one schedule for Alternate, switching every turn, and comparisons with other switching intervals and with switching that depends on the state of the search are left for future work.
Fifth, Kimi ran at a higher reasoning effort than GPT and Claude in the main runs, and the additional runs at lower efforts, which covered only Kimi and only No policy and Alternate, separate the effect of the model from that of the effort only in part.

\section{Conclusion}

We used an LLM agent whose search policy can be specified in the prompt (E4 Agent) and let three models search for solid electrolytes starting from LGPS, changing only the instruction while keeping the presentation of the history fixed.
Without a search-policy instruction, the agent searched near the starting structure, just as it did when instructed to exploit, and almost never proposed a candidate that it predicted to fall below the starting structure.
When instructed to explore, the agent moved to other structural types, and most of the large increases in the diffusion coefficient occurred in Explore turns, contrary to the agent's own predictions, but under Explore alone few of the candidates far from the starting structure were eligible and surpassed it.
When the two instructions alternated, Exploit turns repeatedly refined the candidates in the structural types that Explore turns had reached, the share of such candidates that were eligible and surpassed the starting structure rose from 4--18\% under Explore alone to 34--43\%, and the number of reasoning tokens was about half that under Explore alone.
These behaviors were common to the three models and, for Kimi, persisted when the reasoning effort was changed in the conditions tested.
Thus, because an agent given no instruction leans toward exploitation, exploration has to be stated explicitly as an instruction, and what that instruction changed appears to be the range of what the agent may propose.
However, the structural types that Explore reached were known ones.
Moreover, we used only one starting structure, one test case and three runs per condition, so the effect on the diffusion coefficient reached, and whether the same behavior appears in other material systems, remain to be confirmed.
Switching the instructions according to the state of the search and eliciting proposals beyond the known families are the next challenges in making LLM agents search for materials creatively.

\section{Methods} %

\subsection{Search task and workflow}

We ran an LLM agent that searched for solid electrolytes and examined how the search policy affected the outcome of the search.
Starting from LGPS, the agent proposed three candidate structures in each turn.
For each candidate, we computed the Li diffusion coefficient $D$, the diffusion coefficient of the host lattice $D_\mathrm{host}$, the band gap and the energy above the convex hull $E_\mathrm{hull}$, and added the results to the input of the next turn (Fig.~\ref{fig:overview}b).
At the start of each run, LGPS itself was evaluated by the same procedure as the candidates and served as the reference for the search.
Each run consisted of 30 turns, and we performed three independent runs under each of the four conditions (No policy, Explore, Exploit and Alternate).

\subsection{Search policies}

We defined two search policies: Explore, which searches regions far from the known high-performing candidates, and Exploit, which searches their neighborhood (Table~\ref{tab:search_policy}).
With these, we compared four conditions: no search policy (No policy), a fixed search policy (Explore or Exploit), and a search policy that switches every turn, starting with Explore (Alternate).
All four conditions are settings of E4 Agent and differ only in whether and how the search-policy instruction is given.
The search-policy instruction was added to the user message of each turn, and all other instructions were the same under all conditions.
The full text of each instruction is given in Prompts~\ref{prm:explore} and \ref{prm:exploit} of the Supporting Information.

\begin{table}[tb]
  \centering
  \caption{\textbf{Summary of the Explore and Exploit instructions.}}
  \label{tab:search_policy}
  \small
  \renewcommand{\arraystretch}{1.3}
  \begin{tabular}{
    >{\raggedright\arraybackslash}m{0.20\linewidth}
    >{\raggedright\arraybackslash}m{0.35\linewidth}
    >{\raggedright\arraybackslash}m{0.35\linewidth}
    }
    \toprule
    Aspect
    & \multicolumn{1}{c}{Explore}
    & \multicolumn{1}{c}{Exploit} \\
    \midrule
    Search region
    & Far from known high-performing candidates
    & Neighborhood of known high-performing candidates \\
    Structure
    & Different structure types and anion frameworks
    & Same or similar structure types and anion frameworks \\
    Composition
    & Different element groups and large compositional changes
    & Same element groups and small compositional variations \\
    Magnitude of change
    & Multiple-element substitutions, different material systems
    & Single-element substitutions, small amounts of doping,
    fine adjustments \\
    Score priority
    & New high-score regions
    & Short-term high scores \\
    \bottomrule
  \end{tabular}
\end{table}

\subsection{E4 Agent}

E4 Agent is an LLM agent that proposes candidate structures by editing known crystal structures in Python, with the search policy given in the prompt at every turn.
We used three models: GPT-6.2 Sol\cite{openai2026gpt62}, Claude Opus 5.5\cite{anthropic2026opus55} and Kimi K3.1 Pro\cite{moonshot2026kimi31}.
GPT was called through the OpenAI Responses API, Claude through the Anthropic API, and Kimi through OpenRouter, served by DigitalOcean.
The reasoning effort was left at each provider's default, which was \texttt{medium} for GPT and Claude and \texttt{max} for Kimi.
All models were accessed between 30 November 2026 and 9 December 2026.

The system prompt gave the agent the objective of the search, the constraints on candidate structures, the evaluation method and the way to propose candidates.
The objective was to find the structure with the highest Li tracer diffusion coefficient $D$ at 600~K among the candidates that meet all three solid-electrolyte criteria (remaining solid, being an electronic insulator and being thermodynamically stable).

In each turn, the user message gave the search history so far, the diffusion coefficient of LGPS as the reference, the available parent structures, the best candidate so far and the search policy.
The search history listed, for LGPS and every previous candidate, $D$ and $D_\mathrm{host}$ (the mean, the value from each MD run and the standard deviation), the band gap and $E_\mathrm{hull}$, and for the candidates also the code that generated them and the $D$ that the agent had predicted at submission.
Each entry stated whether it met all three criteria and, if not, which criteria it failed, together with their thresholds (for example, band gap $<$ 1.0~eV).
The thresholds were also given in the system prompt.
After the evaluation of each turn, the agent was asked to reflect on its predictions in light of the computed values, and this reflection was added to the search history\cite{Shinn2023-ad}.
The best candidate so far was the structure with the highest $D$ among those that met the three criteria, including LGPS.
Under all conditions, the search-policy instruction was followed by an instruction to propose chemically valid, charge-balanced candidates.

Based on this information, the agent edited known crystal structures in Python and proposed three candidate structures in each turn.
The agent had up to ten interaction rounds in a turn, and only the candidates submitted within these ten rounds were evaluated.
In six turns of the runs with Kimi, fewer than three candidates were submitted (none in three turns and two in three turns), so the 36 runs gave 3228 candidates in total.
The full texts of the system prompt and the user message are given in Prompts~\ref{prm:coder} and \ref{prm:coder_user0} of the Supporting Information, respectively.

\subsection{Evaluation of candidates}

The submitted structures were relaxed and simulated by MD with TorchSim\cite{Cohen2025-ju}, using MACE-OMAT (medium-omat-0)\cite{Batatia2022-yu, Batatia2025-hx, Barros-Luque2026-hm} as the interatomic potential.
A structure was evaluated only if it had no partially occupied sites, contained at most 110 atoms, had no two atoms closer than 0.5~\AA, contained both Li and at least one other element, and consisted only of elements present in the training data of MACE-OMAT.
Each structure was expanded into a supercell of about 900 atoms with every lattice vector at least 12~\AA{} long, and after the atomic positions and the cell were relaxed, three MD simulations of 30~ps each were run in the NVT ensemble at 600~K with independent initial velocities.
No $D$ was assigned to a candidate if any of its three MD runs failed to complete, for example because the temperature diverged.

The Li tracer diffusion coefficient $D$ was obtained from the Einstein relation $\langle|\mathbf{r}(t)-\mathbf{r}(0)|^2\rangle = 6Dt$, as one sixth of the slope of a least-squares linear fit over 5--30~ps to the mean squared displacement (MSD) averaged over all Li atoms, after the drift of the center of mass of the whole system was removed\cite{He2018-fi}.
The $D$ of each candidate is the mean of the values from the three MD runs, and their standard deviation was taken as its spread.
The diffusion coefficient of the atoms other than Li (the host lattice), $D_\mathrm{host}$, was obtained in the same way from the MSD after the drift of the center of mass of the host lattice was removed.
A candidate was regarded as solid if its $D_\mathrm{host}$, averaged over the three runs, was at most $2.0\times10^{-7}$~cm$^2$/s.

Separately from the supercell, the atomic positions and the cell of the submitted unit cell were relaxed with MACE-OMAT, and the band gap and $E_\mathrm{hull}$ were computed for the relaxed structure.
The band gap was obtained from the eigenvalues on the $k$-point mesh of a single-point density functional theory (DFT) calculation with the PBE functional\cite{Perdew1996-dj} using VASP\cite{Kresse1996-hd}, which ran on CPU nodes in parallel with the MD on GPUs.
$E_\mathrm{hull}$ was computed from the MACE-OMAT energies against a convex hull built from Materials Project\cite{Jain2013-pc} phases relaxed with the same potential.
The reference phases were the GGA and GGA+U phases of the same chemical system that lie within 0.1~eV/atom of the Materials Project convex hull, and the MP2020 correction with the OMat24 parameters was applied to the energies of both the candidate and the reference phases\cite{Wang2021-dw, Barros-Luque2026-hm}.
The three solid-electrolyte criteria were that a candidate is solid, has a band gap of at least 1.0~eV (electronic insulator)\cite{Honrao2021-yy} and has an $E_\mathrm{hull}$ below 0.1~eV/atom (thermodynamic stability)\cite{Sun2016-so,Choi2026-gx}, and only the candidates that met all three were subject to the optimization.
A criterion that could not be evaluated, for example because the relaxation of the unit cell did not converge or the DFT calculation did not finish within the time limit, was counted as not met.
The four values and the outcome for each criterion were returned to the agent in every turn, before it proposed the next candidates.
Details of the calculations are given in Section~\ref{app:screening} of the Supporting Information.

The reference $D_\mathrm{LGPS}$ was obtained by evaluating mp-696128 from the Materials Project (an ordered approximant of LGPS, space group $P4_2mc$, 50 atoms) at the start of each run by the same procedure as the candidates.
For LGPS, however, nine MD simulations with independent initial velocities were run, and their mean was taken as $D_\mathrm{LGPS}$.
$D_\mathrm{LGPS}$ was (1.01--1.23)$\times10^{-5}$~cm$^2$/s (mean $1.13\times10^{-5}$~cm$^2$/s).
LGPS had a band gap of 2.08~eV and an $E_\mathrm{hull}$ of 0.030~eV/atom and thus met all three criteria.
The results for LGPS were given to the agent as the first entry of the search history (Prompt~\ref{prm:coder_user0} of the Supporting Information).

\subsection{Analysis metrics}

We measured how much each candidate differs from LGPS as a distance from LGPS, separately for structure and for composition.
For the structural distance, we used the average minimum distance (AMD)\cite{Widdowson2022-lk}.
The AMD of a structure is a vector whose $k$th entry is the distance from an atom to its $k$th nearest neighbor, averaged over the atoms in the unit cell, and we took the Chebyshev distance between the AMDs of two structures as the structural distance.
For the compositional distance, we used the element movers distance (ElMD)\cite{Hargreaves2020-oq}.
The ElMD is the minimum amount of work needed to transform the distribution of elements in one composition into that in the other.
Both distances were computed between the submitted unit cell (before relaxation) and LGPS.
Details of the calculations are given in Section~\ref{app:metrics} of the Supporting Information.

The structural type of each candidate was assigned by comparing its framework with those of 48 known reference structures.
The framework is the structure with the alkali metals removed and with no distinction made among the remaining cations or among the anions, so that the identity of the elements does not matter.
The other alkali metals were removed together with Li because, in almost all candidates that contained them, they occupied Li sites.
A candidate whose framework matched none of the reference structures was labeled unclassified.
Unclassified means that the structure is not among the reference structures; it does not mean that the structure is unknown.
The submitted unit cell (before relaxation) was used for the assignment.
The matching procedure and the sources of the reference structures are given in Section~\ref{app:metrics} of the Supporting Information.

\section*{Data and code availability}

The compositions, crystal structures and computed properties of all 3228 candidates proposed in the 36 runs are available on Zenodo at \url{https://doi.org/10.5281/zenodo.25549733}.
The code of E4 Agent is available on GitHub at \url{https://github.com/shu-ozawa/E4-agent}.

\section*{Acknowledgments}

This study was supported by the Japan Science and Technology Agency (JST) (Grant Nos.\ JPMJAX24DB and JPMJBS2418) and the Ministry of Education, Culture, Sports, Science and Technology (MEXT), Japan (Grant Nos.\ 24H00042 and 26K01205).
This study was also supported by the MEXT Supporting Pioneering Research through AI for 1000 Discovery challenges Program (SPReAD) (Grant No.\ JPMXP1726304204).

\section*{Declaration of generative AI and AI-assisted technologies in the manuscript preparation process}

During the preparation of this work, the authors used Claude Code (Anthropic) and ChatGPT (OpenAI) to assist in developing the software used in the experiments and in preparing the manuscript.
The authors reviewed and edited the output as needed and take full responsibility for the content of the published article.

\bibliographystyle{unsrturl}
\bibliography{references}

\newgeometry{margin=25mm}
\setcounter{page}{1}  
\hypersetup{pageanchor=false}  
\setcounter{section}{0}
\setcounter{figure}{0}
\setcounter{table}{0}
\setcounter{equation}{0}
\renewcommand{\thesection}{S\arabic{section}}
\renewcommand{\thesubsection}{\thesection.\arabic{subsection}}
\renewcommand{\thefigure}{S\arabic{figure}}
\renewcommand{\thetable}{S\arabic{table}}
\renewcommand{\theequation}{S\arabic{equation}}
\renewcommand{\theHsection}{S\arabic{section}}
\renewcommand{\theHfigure}{S\arabic{figure}}
\renewcommand{\theHtable}{S\arabic{table}}
\renewcommand{\theHequation}{S\arabic{equation}}
\makeatletter
\renewcommand{\thetcb@cnt@inputprompt}{S\arabic{tcb@cnt@inputprompt}}
\makeatother

\begin{center}
{\LARGE Supporting Information for\\
Escaping Exploitation by Enforcing Exploration\\
in LLM Agents for Materials Discovery\par}
\end{center}
\vspace{1em}

\section{Prompts for the LLM agent}

Table~\ref{tab:prompt_overview} summarizes the roles of the system prompt and the user message given to the LLM agent and how they are updated, and Table~\ref{tab:prompt_components} lists the components of each.
The system prompt is the same under all conditions and in all turns, whereas the user message is updated in each turn according to the state of the search.
Only the instruction on the search policy in the user message differs between conditions.

\begin{table}[!htb]
  \centering
  \caption{\textbf{Roles and update rules of the system prompt and user message.}}
  \label{tab:prompt_overview}
  \small
  \begin{tabular}{@{}lp{0.28\linewidth}p{0.42\linewidth}@{}}
    \toprule
    & System prompt & User message \\
    \midrule
    Role & Defines the search task & Presents the state of the search and tells the agent what to do \\
    Across turns & Fixed & Updated \\
    Across conditions & Fixed & Only the instruction on the search policy changes \\
    Search policy & None & Specified according to the condition \\
    \bottomrule
  \end{tabular}
\end{table}

\begin{table}[!htb]
  \centering
  \caption{\textbf{Components of the system prompt and user message.}}
  \label{tab:prompt_components}
  \small
  \begin{tabular}{@{}ll>{\raggedright\arraybackslash}p{0.60\linewidth}@{}}
    \toprule
    Prompt & Component & Description \\
    \midrule
    System & Search objective
    & Starting from \ce{Li10GeP2S12} (LGPS), find the candidate with the highest Li tracer diffusion coefficient $D$ at 600~K among those that meet the three criteria \\
    & Structural constraints
    & Ordered structure, at most 110 atoms, no two atoms closer than 0.5~\AA{} \\
    & Evaluation method
    & $D$ and $D_\mathrm{host}$ (the diffusion coefficient of the host lattice) from three molecular dynamics (MD) runs, band gap from density functional theory (DFT), energy above the convex hull $E_\mathrm{hull}$ from MACE-OMAT \\
    & Solid-electrolyte criteria
    & Mean $D_\mathrm{host}$ at most $2.0\times10^{-7}$~cm$^2$/s, band gap of at least 1.0~eV, $E_\mathrm{hull}$ below 0.1~eV/atom; a criterion that could not be evaluated counts as not met \\
    & Structure proposal
    & Edit parent structures in Python and propose three candidates \\
    & Feedback
    & Reflect on the results and use them in later turns \\
    \midrule
    User & Search History
    & Generating code, $D$, $D_\mathrm{host}$, band gap, $E_\mathrm{hull}$ and the outcome for the criteria, for LGPS and the previous candidates \\
    & Reference
    & $D$ of LGPS at the start of the run and its standard deviation (the total number of turns was not shown to the agent) \\
    & Available Parents
    & Parent structures available in the current turn \\
    & Current Incumbent
    & Structure with the highest $D$ among those that meet the three criteria, including LGPS \\
    & Search Policy and Action
    & Search policy and the instruction to submit three chemically valid candidates \\
    \bottomrule
  \end{tabular}
\end{table}

\subsection{System prompt}

The full text of the system prompt is given in Prompt~\ref{prm:coder}.

\subsection{User message}

The user message is given in Prompt~\ref{prm:coder_user0}.
Because the values for \ce{Li10GeP2S12} (LGPS) differ slightly between runs, Prompt~\ref{prm:coder_user0} shows them as placeholders such as \texttt{<D>}.
Under No policy, no search policy was specified, and under Explore and Exploit, the corresponding search policy was specified.
Under Alternate, Explore and Exploit were alternated every turn.

\FloatBarrier  
\inputprompt{prm:coder}{System prompt}{prompts/coder_system.txt}

\inputprompt[template]{prm:coder_user0}{User message at turn 0}{prompts/coder_user_turn0.txt}

\inputprompt[explorebox]{prm:explore}{Search Policy: \textcolor{explore!85!black}{Explore}}{prompts/policy_explore.txt}

\inputprompt[exploitbox]{prm:exploit}{Search Policy: \textcolor{exploit}{Exploit}}{prompts/policy_exploit.txt}

\section{Computational details for candidate evaluation}
\label{app:candidate_evaluation}

\subsection{Structural relaxation and molecular dynamics}
\label{app:md}

Table~\ref{tab:simulation_parameters} lists the settings for the structural relaxation and the MD simulations.
The supercells were built with ASE\cite{Hjorth-Larsen2017-us}.
The mean squared displacement (MSD) was measured from the first frame, after correcting for the drift of the center of mass: that of the whole system for Li, and that of the host lattice alone for the host lattice.
The spread of the diffusion coefficient is the sample standard deviation over the MD runs.

\begin{table}[tb]
  \centering
  \caption{\textbf{Parameters for structural relaxation and MD simulations.}}
  \label{tab:simulation_parameters}
  \footnotesize
  \begin{tabular}{@{}ll>{\raggedright\arraybackslash}p{0.30\linewidth}@{}}
    \toprule
    Category & Parameter & Setting \\
    \midrule
    \multirow[c]{3}{*}{Model and software}
    & Interatomic potential & MACE-OMAT (medium-omat-0, mace-torch 0.3.16) \\
    & Simulation package & TorchSim 0.6.2 \\
    & Floating-point precision & float32 \\
    \midrule
    \multirow[c]{2}{*}{Supercell construction}
    & Target number of atoms & $\sim$900 \\
    & Minimum lattice vector length & 12~\AA \\
    \midrule
    \multirow[c]{5}{*}{Structural relaxation}
    & Structures relaxed & MD supercell; submitted unit cell \\
    & Optimizer & FIRE \\
    & Cell filter & Fr\'echet cell filter \\
    & Force convergence threshold (atoms and cell) & 0.05~eV/\AA \\
    & Maximum number of steps & 1000 \\
    \midrule
    \multirow[c]{10}{*}{Molecular dynamics}
    & Ensemble & NVT \\
    & Temperature & 600~K \\
    & Number of independent runs & 3 (9 for LGPS) \\
    & Simulation time per run & 30~ps \\
    & Time step & 2~fs \\
    & Thermostat & Nos\'e--Hoover chain \\
    & Thermostat time constant & 0.1~ps \\
    & Initial velocity distribution & Maxwell--Boltzmann \\
    & Trajectory recording interval & 20~fs \\
    & MSD fitting interval & 5--30~ps \\
    \bottomrule
  \end{tabular}
\end{table}

\subsection{Band gap and energy above the convex hull}
\label{app:screening}

The energy above the convex hull and the band gap were computed for the submitted unit cell after relaxation with MACE-OMAT.
The relaxation was performed once, from the unit cell as submitted, under the same settings as for the supercell (Table~\ref{tab:simulation_parameters}).
For candidates whose relaxation did not converge, the band gap and $E_\mathrm{hull}$ were treated as not evaluated.

We used the projector augmented-wave (PAW) method of Bl\"ochl\cite{Blochl1994-rr} as implemented in VASP by Kresse and Joubert\cite{Kresse1999-jd}.
The DFT calculations used VASP 6.3.0 and followed the \texttt{MPStaticSet} of pymatgen\cite{Ong2013-bc}: the PBE generalized gradient approximation (GGA) functional (GGA+U for some structures, following the Materials Project rules), spin polarization, PAW pseudopotentials (PBE\_64, with W\_sv for W), a cutoff energy of 520~eV and a $k$-point mesh with a reciprocal density of 100 points per \AA$^{-3}$.
Unlike \texttt{MPStaticSet}, symmetry was not used (ISYM=0), and Gaussian smearing was applied (ISMEAR=0, SIGMA=0.05~eV).
The electronic self-consistency loop used ALGO=Fast, as in \texttt{MPStaticSet}, with at most 50 steps (100 in \texttt{MPStaticSet}).
In test calculations, all 229 cases that converged with ALGO=Fast did so within 39 steps, and the 2 cases that did not converge were still diverging at 100 steps.
When the loop did not converge within 50 steps, the calculation was rerun once with the more stable ALGO=Normal and at most 100 steps, as in the first stage of the \texttt{UnconvergedErrorHandler} of custodian.
When VASP stopped because of an inconsistency in the lattice symmetry (Inconsistent Bravais lattice), the calculation was rerun once with SYMPREC changed from $10^{-4}$ to $10^{-3}$.
The parallelization settings were NCORE=4 and KPAR=2 (KPAR=1 for a single $k$-point).
The band gap was taken as the difference between the conduction-band minimum and the valence-band maximum, determined from the occupations on the $k$-point mesh.
The band gap was treated as not evaluated when the self-consistency loop did not converge even with ALGO=Normal, or when the calculation did not finish within 6~h and, after resubmission with that node excluded, again did not finish within 6~h.
Each candidate was submitted as one job on 16 cores, and jobs interrupted by node failures or similar causes were resubmitted at most twice.

The convex hull was built from the GGA and GGA+U calculations of the Materials Project (database version 2026.09.28) by relaxing with MACE-OMAT the atomic positions and the cell of the phases within 0.1~eV/atom of the Materials Project convex hull.
The energy of a candidate was obtained for the unit cell relaxed in float32 by a single-point calculation in float64, as for the reference phases.
The OMat24 energy corrections in the MP2020 scheme\cite{Wang2021-dw, Barros-Luque2026-hm} were applied to both the candidate and the reference phases.
The anion oxidation states needed for the corrections were estimated with pymatgen, and when they could not be estimated (including a timeout of 300~s), the oxidation-state-dependent anion correction was not applied.
When the composition of a candidate lay outside the Materials Project phase diagram, $E_\mathrm{hull}$ was treated as not evaluated.

\subsection{Distance metrics and structural types}
\label{app:metrics}

The distances from LGPS were computed between the submitted unit cell (before relaxation) and mp-696128 of the Materials Project.
The average minimum distance (AMD) was computed with $k=100$, and the $L_\infty$ (Chebyshev) distance was used between two AMD vectors.
The element movers distance (ElMD) was computed with the modified Pettifor scale\cite{Glawe2016-nv} as the scale of the elements.
We used average-minimum-distance 1.6.1, ElMD 0.5.15 and pymatgen 2026.5.4.

The structural type was assigned with the \texttt{StructureMatcher} of pymatgen (\texttt{ltol}=0.2, \texttt{stol}=0.3, \texttt{angle\_tol}=$5^\circ$), applied to the submitted unit cell (before relaxation).
The framework was built by removing the alkali metals (Li, Na, K, Rb and Cs) from the structure and replacing the anions (N, O, F, S, Cl, Se, Br, Te and I) with one element and all the other elements except H with another.
A candidate was compared only with the reference structures whose framework has the same formula (the ratio of cations, anions and H), and when several of them matched, the one with the smallest root-mean-square displacement of the atomic positions was chosen.
Of the 48 reference structures, 46 were taken from the Materials Project, 1 (\ce{Li3AsS4}) from Alexandria\cite{Cavignac2026-rg} and 1 (\ce{LiNbOCl4}) from an experimental structure in the literature\cite{Harfah2026-nf}.
Reference structures whose frameworks match one another were merged into one structural type, giving 39 structural types.
For example, \ce{Li2S} and \ce{LiCl}, in which only a face-centered cubic anion lattice remains after Li is removed, belong to the same structural type.

\begin{table}[tbp]
  \caption{\textbf{Reasons and reflections written by the agent for the candidates that became the best in one Alternate run with GPT (Fig.~\ref{fig:sol_lineage} of the main text).}
  Why is the reason that the agent wrote when it proposed the candidate, and Reflection is what it wrote after seeing the evaluation results of that turn; both are quoted verbatim.
  In the quoted text, $D$ is in cm$^2$/s, a seed refers to an MD run with independent initial velocities, and SD is the standard deviation over the seeds.}
  \label{tab:lineage_notes}
  \scriptsize
  \begin{tabularx}{\textwidth}{rl>{\raggedright\arraybackslash}X>{\raggedright\arraybackslash}X}
\toprule
Turn & Policy & Why (written with the proposal) & Reflection (written after the evaluation) \\
\midrule
3 & Explore & A Cl-rich argyrodite with mixed free-anion sites should reduce Li trapping in individual cages and promote intercage hops while retaining isolated PS4 tetrahedra; predicted D = 3.2e-5 cm\textasciicircum{}2/s. & The argyrodite had the highest mean D, but its lead over the NASICON was smaller than the NASICON's seed-to-seed scatter, so this batch supports both as promising frameworks without establishing which is faster or confirming either proposed hopping mechanism. \\ \addlinespace
4 & Exploit & Raising Cl content to Li5.25PS4.25Cl1.75 adds a Li vacancy and weakens one S-centered cage, which may increase intercage hopping while preserving the PS4 framework. Predicted D = 1.75e-5 cm\textasciicircum{}2/s. & Cl enrichment with a compensating Li vacancy gave the highest qualifying D and less seed-to-seed scatter than dilute Br substitution, but the comparison does not isolate the vacancy's contribution. \\ \addlinespace
6 & Exploit & Taking the incumbent to Li5PS4Cl2 removes the last strongly Li-binding free sulfide and introduces one more Li vacancy; more uniform cage energies may improve intercage hopping. Predicted D = 2.20e-5 cm\textasciicircum{}2/s. & Full free-sulfide replacement gave a higher mean D than partial replacement in this batch, but the three-seed results do not separate the effects of anion chemistry, Li vacancy concentration, and vacancy arrangement. \\ \addlinespace
8 & Exploit & A dilute Br substitution on a 4a cage site may soften the local Li hopping barrier without reintroducing divalent free sulfide or changing the Li vacancy count. Predicted D = 2.48e-5 cm\textasciicircum{}2/s. & Br substitution gave the highest mean D in this batch, but its small gain over the parent was within seed-to-seed scatter, so the data do not establish that Br improved Li transport. \\ \addlinespace
10 & Exploit & Replacing the incumbent's single Br with I may further soften the 4a cage environment; modest expansion should accommodate the larger iodide without changing vacancy concentration or disrupting the PS4 tetrahedra. Predicted D = 2.54e-5 cm\textasciicircum{}2/s. & The 4a iodide variant had the highest mean D in this batch, but its lead over the two-Br variant was comparable to the seed-to-seed scatter, so these results do not establish that iodide improves transport. \\ \addlinespace
15 & Explore & Linking Nb oxychloride octahedra into two-dimensional Nb--O sheets should suppress the host mobility seen in the chain prototype while leaving a Cl-lined gallery for Li hopping. Predict D = 1.95e-5 cm\textasciicircum{}2/s. & The Nb oxychloride was the only design in this batch to combine fast Li diffusion with negligible host diffusion, consistent with---but not proof of---the proposed separation of Li transport in the galleries from framework motion. \\ \addlinespace
16 & Exploit & One W(VI)-for-Nb(V) substitution with a compensating Li vacancy may add accessible destinations for Li hops without breaking the corner-sharing oxide sheets. Predicted D = 4.40e-5 cm\textasciicircum{}2/s. & The W-plus-vacancy variant had the highest mean D and the lowest seed-to-seed scatter, but its lead over the Ta and Br variants was smaller than their seed SDs, and the batch does not isolate the vacancy's effect from that of W substitution. \\ \addlinespace
18 & Exploit & A small lateral shift between neighboring Nb--O sheets may widen the narrowest Cl-lined gallery windows while preserving the rigid in-plane framework and the incumbent Li vacancy concentration. Predicted D = 4.45e-5 cm\textasciicircum{}2/s. & The sheet shift gave the highest mean D and the second W--vacancy pair the lowest, but the differences were comparable to seed-to-seed scatter and do not establish a transport benefit from shifting the sheets or a penalty from adding vacancies. \\ \addlinespace
20 & Exploit & Adding a single isovalent Ta(V) site next to the W-associated vacancy may change the local Li site-energy contrast without changing carrier count or breaking the oxide sheet; predicted D = 4.43e-5 cm\textasciicircum{}2/s. & Ta substitution gave the highest mean D and the lowest seed-to-seed scatter in this batch, but its lead over the wider gallery was smaller than that variant's seed SD, and the measurements do not establish that Ta changed Li site energies. \\ \addlinespace
26 & Exploit & Moving the vacancy to the other nearby W-side well, on the opposite side of the Ta row, may give it a lower-barrier route through the chloride gallery without changing dopant or carrier concentrations. Predicted D = 4.62e-5 cm\textasciicircum{}2/s. & Vacancy relocation gave the highest qualifying mean \(D\), but its gain over the parent was smaller than its seed-to-seed scatter, so the result does not establish that the new vacancy position lowered a hopping barrier. \\ \addlinespace
\bottomrule
\end{tabularx}

\end{table}

\section{Additional runs with Kimi at lower reasoning effort}
\label{app:effort}

\begin{figure}[!htb]
  \centering
  \includegraphics[width=\linewidth]{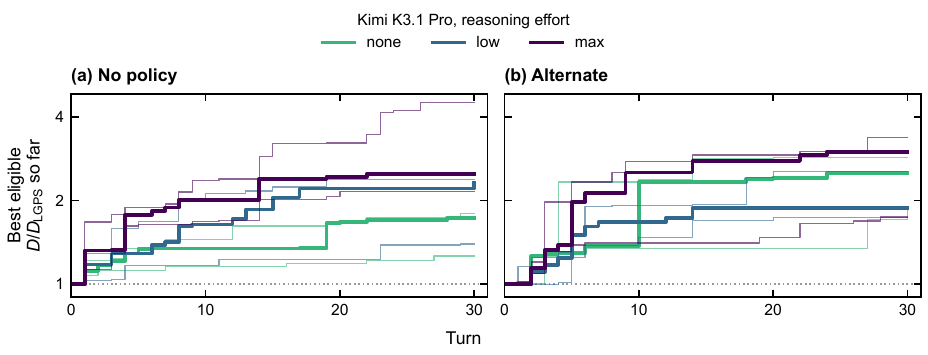}
  \caption{\textbf{Best \DD{} reached by Kimi at each reasoning effort.}
  The highest \DD{} among the eligible candidates proposed up to each turn is shown for (a) No policy and (b) Alternate.
  Thin lines are the individual runs and thick lines are the medians of the three runs.}
  \label{fig:effort_best_so_far}
\end{figure}

\begin{figure}[tb]
  \centering
  \includegraphics[width=\linewidth]{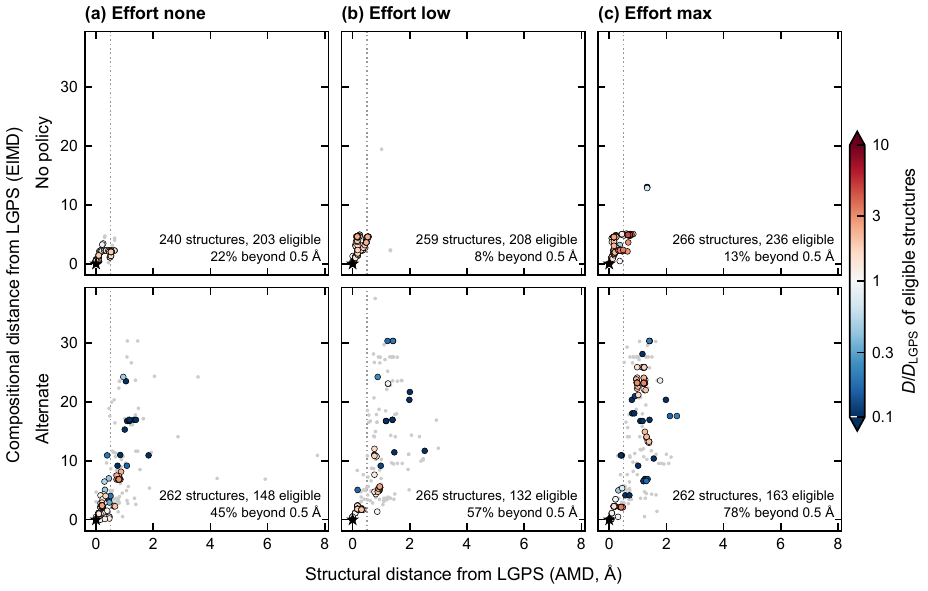}
  \caption{\textbf{Distances from LGPS of the candidates proposed by Kimi at each reasoning effort.}
  The structural distance (AMD) and compositional distance (ElMD) from LGPS are shown for No policy (top) and Alternate (bottom) with effort (a) \texttt{none}, (b) \texttt{low} and (c) \texttt{max}, with the three runs of each condition plotted together.
  Eligible candidates are colored by \DD{}, the other candidates are gray, and the star marks LGPS.
  The dotted line marks a structural distance of 0.5~\AA, and each panel gives the percentage of the candidates beyond it.}
  \label{fig:effort_distance_map}
\end{figure}

To examine the influence of the reasoning effort, we repeated the No policy and Alternate conditions with Kimi at the effort settings \texttt{low} and \texttt{none}, with three runs of 30 turns each (12 runs in total).
All settings other than the reasoning effort were the same as in the runs in the main text, in which Kimi ran at its default effort, \texttt{max}.
The model was accessed for these additional runs between 12 December 2026 and 16 December 2026.
Table~\ref{tab:effort} summarizes the runs, Fig.~\ref{fig:effort_best_so_far} shows the best \DD{} reached and Fig.~\ref{fig:effort_distance_map} shows the distances of the candidates from LGPS.

\begin{table}[!htb]
  \centering
  \caption{\textbf{Runs with Kimi at the reasoning efforts \texttt{none}, \texttt{low} and \texttt{max}.}
  Each value is the median of the three runs, with the minimum and maximum in parentheses.
  Best \DD{} is the highest \DD{} among the eligible candidates of a run.
  No sulfur is the percentage of the candidates that contain no sulfur, and Predicted below LGPS is the percentage of the candidates for which the agent predicted a $D$ lower than that of LGPS.
  Output tokens is the number of output tokens per turn, which includes the reasoning tokens.
  The \texttt{max} runs are those in the main text.}
  \label{tab:effort}
  \footnotesize
  \begin{tabular}{llrrrr}
\toprule
Condition & Effort & Best $D/D_\mathrm{LGPS}$ & No sulfur (\%) & Predicted below LGPS (\%) & Output tokens ($10^3$) \\
\midrule
No policy & none & 1.7 (1.3--1.8) & 1 (0--12) & 0 (0--0) & 1.6 (1.4--1.6) \\
 & low & 2.3 (1.4--2.4) & 1 (0--1) & 0 (0--0) & 3.4 (2.9--3.4) \\
 & max & 2.5 (2.2--4.5) & 1 (1--3) & 0 (0--0) & 17.0 (15.7--17.4) \\
\midrule
Alternate & none & 2.5 (1.9--2.9) & 33 (16--69) & 16 (10--25) & 3.5 (2.0--4.3) \\
 & low & 1.9 (1.7--2.5) & 48 (30--80) & 7 (6--10) & 3.7 (3.5--4.2) \\
 & max & 3.0 (1.7--3.4) & 82 (58--87) & 9 (6--10) & 21.1 (20.0--23.5) \\
\bottomrule
\end{tabular}

\end{table}

\FloatBarrier

\end{document}